\documentclass[conference]{IEEEtran}
\IEEEoverridecommandlockouts

\usepackage{times}
\usepackage[numbers,sort&compress]{natbib}
\usepackage{amsmath,amssymb,graphicx,booktabs}
\usepackage{mathtools}
\usepackage{amsthm}
\usepackage{algorithm}
\let\labelindent\relax
\usepackage{enumitem}
\usepackage{balance}
\usepackage[bookmarks=true]{hyperref}
\usepackage{color}
\usepackage{xcolor}

\definecolor{referencegreen}{HTML}{00B050}
\definecolor{citationblue}{HTML}{0000FF}
\hypersetup{pdfauthor={Anonymous Authors}, colorlinks=true,
  linkcolor=referencegreen, citecolor=citationblue, urlcolor=black}

\renewcommand{\eqref}[1]{\hyperref[#1]{\textup{\normalfont(\ref*{#1})}}}
\newcommand{\figref}[2][]{\hyperref[#2]{Fig.~\ref*{#2}#1}}
\newcommand{\tabref}[2][]{\hyperref[#2]{Tab.~\ref*{#2}#1}}
\newcommand{\algref}[2][]{\hyperref[#2]{Alg.~\ref*{#2}#1}}
\newcommand{\secref}[2][]{\hyperref[#2]{Sec.~\ref*{#2}#1}}
\newcommand{\lemref}[2][]{\hyperref[#2]{Lemma~\ref*{#2}#1}}

\theoremstyle{plain}
\newtheorem{remark}{Remark}

\newtheorem{lemma}{Lemma}

\makeatletter
\AtBeginDocument{%
  \renewcommand{\NAT@open}{[}%
  \renewcommand{\NAT@close}{]}%
  \let\DSToriginalcite\@cite
  \renewcommand{\@cite}[3]{\color{citationblue}\DSToriginalcite{#1}{#2}{#3}}%
}
\def\@IEEEproof[#1]{\par\noindent{\itshape #1: }}
\renewcommand{\tablename}{Table}
\renewcommand{\thetable}{\arabic{table}}
\let\DSToriginalmakecaption\@makecaption
\long\def\@makecaption#1#2{%
  \ifx\@captype\@IEEEtablestring
    \noindent\parbox{\linewidth}{\normalfont\small #1: #2}\par
    \@IEEEtablecaptionsepspace
  \else
    \DSToriginalmakecaption{#1}{#2}%
  \fi}
\makeatother

\begin{document}

\title{$\Delta$-Plan: World-Model Planning Before the Next Frame via Differential Solution Tracking}

\author{Run Wang$^{1}$, Liang Wu$^{2,*}$, Alapati Tuerxun$^{1}$, J\'an Drgo\v{n}a$^{2}$, Yilin Mo$^{1,*}$%
\thanks{$^*$Corresponding authors: Liang Wu and Yilin Mo.}%
\thanks{$^{1}$Run Wang, Alapati Tuerxun, and Yilin Mo are with the Department of Automation, Tsinghua University, Beijing, China. \texttt{\{wangrun24,alpttex25\}@mails.tsinghua.edu.cn}, \texttt{ylmo@tsinghua.edu.cn}.}%
\thanks{$^{2}$Liang Wu and J\'an Drgo\v{n}a are with Johns Hopkins University, Baltimore, MD 21218, USA. \texttt{\{wliang14,jdrgona1\}@jh.edu}.}%
}

\maketitle

\begin{abstract}
  World models enable robots to predict the consequences of candidate actions and optimize action sequences at inference time without additional policy training. However, online optimization can delay responses to new observations and external disturbances. We present $\Delta$-Plan, a controller that enables fast feedback with frozen world models by tracking the sensitivity of optimal action sequences to the initial state. Unlike existing methods that initiate replanning only after a new frame arrives, $\Delta$-Plan prepares the feedback response in advance, enabling \textit{Preparation--Feedback Separation}: computationally expensive operations run in parallel with the execution of the current action. Upon receiving a new observation, the controller applies a differential correction using precomputed derivatives, without repeated optimization rollouts or further world-model differentiation. Experiments on nine simulated vision-based tasks demonstrate competitive success rates and returns under both latent-distance and learned objectives. $\Delta$-Plan achieves feedback latencies of 1.01--5.33\,ms, up to $135\times$ faster than the evaluated sampling-based online planners, with preparation time reported separately. These results demonstrate that frozen visual world models can support millisecond-scale feedback without additional policy training.
\end{abstract}

\IEEEpeerreviewmaketitle

\section{Introduction}

\begin{figure*}[t]
  \centering
  \setlength{\abovecaptionskip}{-7pt}
  \includegraphics[width=\textwidth]{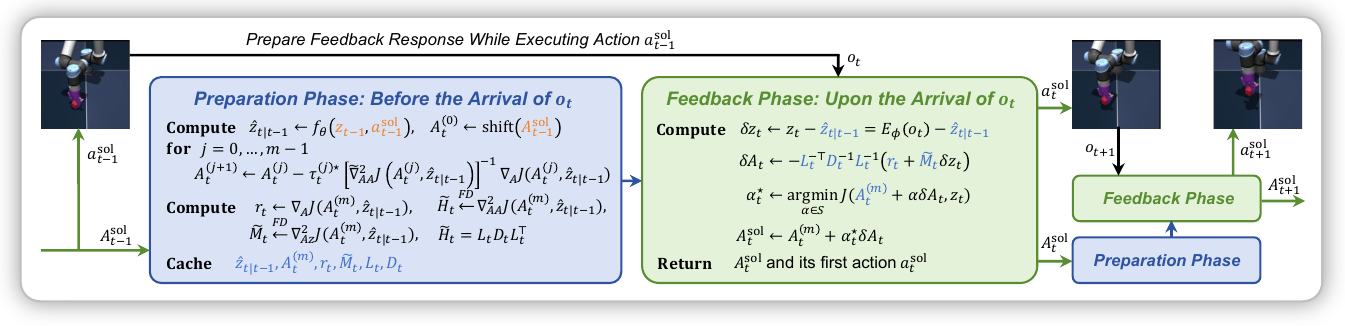}
  \caption{\textbf{Overview of proposed method.} $\Delta$-Plan prepares a $\delta z_t \to \delta A_t$ correction response during executing the current action $a_{t-1}^{\mathrm{sol}}$. Upon receiving the new frame $o_t$, $\Delta$-Plan applies a DST correction using the prepared response, without world model differentiation or repeated rollouts.}
  \vspace{-15pt}
\end{figure*}

World models enable a robot to imagine the consequences of candidate actions without executing them in the environment. Recent work has demonstrated their effectiveness in maze navigation~\cite{sobal2026learning, psenka2026parallel, wang2026temporal}, object manipulation~\cite{hansen2024td, zhou2025dinowm, maes2026leworldmodel, assran2025v}, and locomotion~\cite{hansen2024td, pmlr-v306-spieler26a}. Broadly, world models support two approaches to control: \textit{offline policy learning}, in which a policy network is trained using the learned model~\cite{liao2026supermimic, georgiev2025pwm}, and \textit{online planning}, in which action sequences are optimized at inference time~\cite{maes2026leworldmodel, zhang2026hierarchical, pmlr-v306-spieler26a}. We focus on the latter, which allows robots to adapt to changing goals and cost functions without retraining a policy. Many existing world-model controllers begin costly online optimization only after a new frame arrives~\cite{hansen2024td, maes2026leworldmodel, wang2026temporal, zhang2026hierarchical, pmlr-v306-spieler26a}. When that observation reveals prediction errors or external disturbances, this waiting time delays the corrective response. Such delays are particularly problematic in dynamic tasks that require rapid corrections~\cite{luo2024smooth}. In fact, while the physical system executes the current action and moves forward, the controller typically remains computationally idle with respect to the next planning task, initiating computationally expensive optimization only after the next observation arrives.

This opportunity is largely left unexploited by conventional approaches and inspires us to pursue a different design objective: \textit{rather than reducing the total planning time, we seek to minimize the computation remaining after a new observation arrives by moving as much work as possible into the preceding action-execution interval}. \textbf{This raises our central question: can a world-model controller plan before the next frame arrives to enable fast feedback control?}

\subsection{Related Work}

Many world-model controllers use zeroth-order methods such as the cross-entropy method (CEM)~\cite{hafner2019learning, zhou2025dinowm, maes2026leworldmodel} and model predictive path integral (MPPI) control~\cite{hansen2024td} to search for actions at inference time. These methods repeatedly sample action sequences, evaluate their predicted outcomes with the world model, and refine the sampling distribution to favor higher-scoring candidates. Although candidate evaluations can be parallelized and require only forward model predictions, repeated rollouts remain on the feedback path. Warm-starting reduces search effort but does not shift this computation before the next observation.

Differentiable world models provide action gradients for online optimization under model predictive control (MPC)~\cite{levine2020prediction, rybkin2021model, zhang2026hjepa}. While gradient information enables direct optimization of action sequences, gradient-based methods can be computationally demanding and may be slower or less effective than sampling-based search in some settings~\cite{zhou2025dinowm, qi2026inference}. When optimization starts only after a new observation arrives, model rollouts and differentiation result in feedback latency.

A complementary line of work addresses computational timing through continuation methods~\cite{ohtsuka2004continuation}, advanced-step NMPC~\cite{zavala2009advanced}, and real-time iteration (RTI) methods~\cite{diehl2005real, gros2020linear}. These approaches exploit predicted states to move optimization into a preparation phase before the next measurement, with additional preparation iterations improving the approximate solution available for feedback~\cite{frey2024advanced}. They have enabled fast robotic control with physical-state models and learned residual dynamics~\cite{shen2017modified, salzmann2023real, mastalli2019feedback}.

However, whether such preparation--feedback separation can be effectively realized with visual world models remains open. In particular, preparing a reliable latent-space response to prediction errors revealed by subsequent images requires derivatives of the learned model, whose computation can be prohibitively expensive. This motivates an approach that constructs the required feedback response efficiently before the next observation arrives.

\subsection{Contributions}
We present $\Delta$-Plan, a controller that prepares latent-space feedback using frozen world models before the next frame arrives via Differential Solution Tracking (DST). DST uses local derivatives to track the sensitivity of the optimized action sequence to the initial state, accounting for both prediction errors and residual optimization errors, without requiring replanning from scratch. Our contributions are threefold:
\begin{itemize}[leftmargin=*,labelindent=0pt]
  \item \textbf{Preparation--Feedback Separation.}
        We introduce $\Delta$-Plan that shifts world-model optimization and response construction into the action-execution interval, enabling low-latency feedback upon receiving a new observation.
  \item \textbf{Batched Derivative Construction.}
        We develop a batched finite-difference approach to approximate the action Hessian and mixed derivative from exact first-order gradients, avoiding second-order automatic differentiation. Precomputing these matrices and their factorization eliminates world-model differentiation and matrix factorization from the feedback phase.
  \item \textbf{Closed-Loop Evaluation.}
        We evaluate $\Delta$-Plan on nine simulated vision-based tasks with latent-distance and learned objectives. $\Delta$-Plan achieves competitive task performance with 1.01--5.33\,ms feedback latency, up to $135\times$ faster than the evaluated sampling-based planners, with preparation time reported separately.
\end{itemize}

\section{Problem Formulation}
\label{sec:problem-formulation}
In general, a world-model controller selects an action sequence by solving the following MPC problem repeatedly:
\begin{equation}
  \label{eq:general-mpc}
  \begin{aligned}
    \min_{\left\{a_{t+k}\right\}_{k=0}^{T-1}} & ~ \sum_{k=0}^{T-1} \underbrace{\ell_k\left(\hat{z}_{t+k}, a_{t+k}; z_{\mathrm{goal}}\right)}_{\text{stage cost}} + \underbrace{V\left(\hat{z}_{t+T}; z_{\mathrm{goal}}\right)}_{\text{terminal cost}} \\
    \text{s.t.}                               & ~ \hat{z}_{t+k+1} = f_\theta\left(\hat{z}_{t+k}, a_{t+k}\right),~\text{\footnotesize{(world model dynamics)}}                                                                                         \\
                                              & ~\hat{z}_t = z_{t},~\text{\footnotesize{(initial state)}}
  \end{aligned}
\end{equation}
Here $T$ denotes the horizon length, while $\ell_k(\cdot)$ and $V(\cdot)$ denote the stage costs and terminal cost, respectively. The optimization variable $a_{t+k}$ represents the action at time step $t+k$, and $\hat z_{t+k}$ denotes the corresponding predicted latent state. The initial state $z_t$ is obtained by encoding the current observation $o_t$ through a frozen pretrained encoder $E_\phi$, i.e., $z_t=E_\phi(o_t)$. For history-dependent world models, $z_t$ additionally incorporates the past features and actions required by the model. The function $f_\theta(\cdot,\cdot)$ represents a frozen action-conditioned world model that predicts the next latent state given the current state and action. Finally, $z_{\mathrm{goal}}$ denotes the goal representation, obtained by encoding the goal observation $o_{\mathrm{goal}}$ as $z_{\mathrm{goal}}=E_\phi(o_{\mathrm{goal}})$.

In this work, we adopt a receding-horizon strategy, executing only the first optimized action and replanning upon receiving the next observation, rather than executing multiple actions as in action-chunking strategies.

We distinguish two phases: the \textit{preparation phase}, which overlaps with the execution of the current action and prepares an action sequence and its sensitivity at the predicted latent state, and the \textit{feedback phase}, which uses the newly observed prediction error to correct the prepared sequence and issue an updated command. We define the corresponding computation intervals as the \textit{preparation time} and \textit{feedback time}, respectively.

\section{Differential Solution Tracking}
\label{sec:dst}

\subsection{Tracking Optimal Actions}
Let $A_t$ denote the stacked action sequence $A_t \triangleq \begin{bmatrix}
    a_t^\top & \cdots & a_{t+T-1}^\top
  \end{bmatrix}^\top\in\mathbb{R}^{Td_a}$, where $d_a$ is the action dimension. Given an initial state $z_t$, the world-model dynamics recursively determine the predicted state trajectory from $A_t$. Substituting these states into the stage and terminal costs eliminates the state variables, while automatically satisfying the dynamics constraints. Then, MPC~\eqref{eq:general-mpc} admits the equivalent condensed form as follows,
\begin{equation}
  \min_{A_t\in\mathbb{R}^{Td_a}} J(A_t,z_t,z_{\mathrm{goal}}).
\end{equation}
For notational simplicity, we omit the goal $z_{\mathrm{goal}}$ and write $J(A_t,z_t)$.

In the \textit{preparation phase}, given the previous latent state $z_{t-1}$ and the executed $a_{t-1}^{\mathrm{sol}}$, which is the first action of the action sequence solution $A_{t-1}^{\mathrm{sol}}$ at time $t-1$, we compute $    \hat{z}_{t|t-1}=f_\theta(z_{t-1},a_{t-1}^{\mathrm{sol}})$, where $\hat{z}_{t|t-1}$ denotes the \textit{predicted state} at time step $t$ before the current observation $o_t$ available. In the \textit{feedback phase}, upon receiving the current observation $o_t$, the current latent state $z_t=E_{\phi}(o_t)$ is available, and thus we can compute the prediction error defined as $\delta z_t \triangleq z_t-\hat z_{t|t-1}.$

\begin{lemma}[\textbf{Local Differentiability and Sensitivity of the Solution}]
  \label{lem:solution-sensitivity}
  Suppose that $J(A,z)$ is twice continuously differentiable
  in a neighborhood of $(\hat A_t^\star,\hat z_{t|t-1})$, and
  \[
    \nabla_A J(\hat A_t^\star,\hat z_{t|t-1})=0,
    \qquad
    \nabla_{AA}^2J(\hat A_t^\star,\hat z_{t|t-1})\succ 0.
  \]
  Then, there exists a continuously differentiable local
  solution mapping $g$ satisfying $g(\hat z_{t|t-1})=\hat A_t^\star,$ such that $g(z)$ is a strict local minimizer of $J(\cdot,z)$ for all $z$ sufficiently close to $\hat z_{t|t-1}$.
  Furthermore, for a sufficiently small prediction error
  $\delta z_t$, the updated minimizer
  $A_t^\star:=g(\hat z_{t|t-1}+\delta z_t)$ satisfies
  \begin{equation}\label{eq:solution-expansion}
    \colorbox{blue!10}{$\displaystyle
      A_t^\star = \hat{A}_t^\star -\left[\nabla^2_{AA}J\right]^{-1}\nabla^2_{Az}J\delta z_t+o(\|\delta z_t\|)
    $}
  \end{equation}
  where the derivatives are evaluated at
  $(\hat A_t^\star,\hat z_{t|t-1})$.
\end{lemma}

\begin{proof}
  Define $F(A,z)\triangleq\nabla_A J(A,z)$. Since
  $F(\hat A_t^\star,\hat z_{t|t-1})=0$ and
  $\nabla_A F=\nabla_{AA}^2J$ is nonsingular at the point $(\hat A_t^\star,\hat z_{t|t-1})$,
  \textit{the Implicit Function Theorem} guarantees the existence of a unique local continuously differentiable solution mapping $g(\cdot)$. By continuity of the Hessian, its positive definiteness persists locally, ensuring that $g(z)$ remains a strict local minimizer. Then, differentiating $F(g(z),z)=0$ yields
  \[
    \nabla_{AA}^2J\frac{\partial g}{\partial z}
    +\nabla_{Az}^2J=0.
  \]
  Then, \eqref{eq:solution-expansion} follows from the first-order Taylor expansion of $g$ at $\hat z_{t|t-1}$, which completes the proof.
\end{proof}

\begin{remark}
  The sensitivity in \lemref{lem:solution-sensitivity} allows the controller to prepare an action sequence and its state sensitivity before the next frame arrives, then track the change in the solution via $\Delta A_t \approx \frac{\partial g}{\partial z}\delta z_t$ upon receiving the new observation, rather than replanning from scratch. This differential update motivates the name $\Delta$-Plan.
\end{remark}

\subsection{Correcting Approximate Solutions}
The previous subsection assumes that a local minimizer $\hat{A}_t^\star$ at the predicted state $\hat{z}_{t|t-1}$ is available. In practice, the preparation budget may be insufficient to reach this minimizer. We therefore warm-start the optimization by shifting the previously selected action sequence, discarding its executed first action and appending a nominal terminal action:
\begin{equation}
  \label{eq:shifted-sequence}
  \begin{aligned}
    A_t^{\mathrm{shifted}}
    = \operatorname{shift}(A_{t-1}^{\mathrm{sol}})
    = \left[(a_t^{\mathrm{sol}})^\top,\ldots,
    (a_{t+T-2}^{\mathrm{sol}})^\top,
    a_{\mathrm{nom}}^\top\right]^\top,
  \end{aligned}
\end{equation}
where $a_{\mathrm{nom}}$ denotes the appended nominal action.

During preparation, we refine this sequence with $m$ Newton-type steps. Starting from $A_t^{(0)}=A_t^{\mathrm{shifted}}$, we compute, for $j=0,\ldots,m-1$,
\begin{equation}
  \begin{aligned}
    r_t^{(j)}
     & = \nabla_A J(A_t^{(j)},\hat{z}_{t|t-1}),                 \\ H_t^{(j)}
     & = \nabla_{AA}^2 J(A_t^{(j)},\hat{z}_{t|t-1}),            \\
    \tau_t^{(j)\star}
     & = \underset{\tau\in\mathcal{S}}{\operatorname{argmin}}\,
    J(A_t^{(j)}-\tau[H_t^{(j)}]^{-1}r_t^{(j)},
    \hat{z}_{t|t-1}),                                           \\
    A_t^{(j+1)}
     & = A_t^{(j)}-\tau_t^{(j)\star}[H_t^{(j)}]^{-1}r_t^{(j)}.
  \end{aligned}
\end{equation}
Here $\mathcal{S}\subset[0,\infty)$ is a finite set of step scales. When $m=0$, the shifted sequence is used directly. The resulting sequence $A_t^{(m)}$ may still have a nonzero action gradient. We next extend DST to approximate solutions, accounting for the remaining optimization error together with the prediction error $\delta z_t$.

\begin{lemma}[\textbf{First-Order Correction for Approximate Solutions}]
  \label{lem:approximate-tracking}
  Suppose that $J(A,z)$ is twice continuously differentiable
  in a neighborhood of $(A_t^{(m)},\hat z_{t|t-1})$, with
  \[
    H_t\triangleq \nabla_{AA}^2J(A_t^{(m)},\hat z_{t|t-1})
    \succ 0.
  \]
  Define the stationarity residual and mixed derivative as
  \begin{equation}\label{eq:nominal-derivatives}
    r_t\triangleq\nabla_AJ(A_t^{(m)},\hat z_{t|t-1}),
    \qquad M_t\triangleq\nabla_{Az}^2J(A_t^{(m)},\hat z_{t|t-1}).
  \end{equation}
  For sufficiently small $r_t$ and $\delta z_t$, the unique solution of the first-order linearized stationarity condition is given by
  \begin{equation}
    \label{eq:update-action}
    \colorbox{blue!10}{$\displaystyle
      A_t^{\mathrm{corrected}}=A_t^{(m)}-H_t^{-1}\left[r_t+M_t\delta z_t\right].
    $}
  \end{equation}
  Furthermore, this corrected sequence satisfies
  \begin{equation}
    \nabla_AJ(A_t^{\mathrm{corrected}},\hat z_{t|t-1}+\delta z_t)
    =o(\|r_t\|+\|\delta z_t\|).
  \end{equation}
\end{lemma}

\begin{proof}
  A first-order Taylor expansion of the action gradient around $(A_t^{(m)},\hat z_{t|t-1})$ gives
  \[
    \begin{aligned}
       & \nabla_AJ(A_t^{(m)}+\delta A_t,\hat z_{t|t-1}+\delta z_t) \\
       & \quad =
      r_t+H_t\delta A_t+M_t\delta z_t
      +o(\|\delta A_t\|+\|\delta z_t\|).
    \end{aligned}
  \]
  Setting the linearized gradient to zero yields
  \[
    H_t\delta A_t=-r_t-M_t\delta z_t.
  \]
  Since $H_t\succ0$, this system admits a unique solution, namely $\delta A_t=-H_t^{-1}(r_t+M_t\delta z_t)$. Substituting this correction into the Taylor expansion completes the proof.
\end{proof}

\begin{remark}
  The DST correction in \eqref{eq:update-action} jointly compensates for optimization inaccuracy and prediction error. In particular, setting $\delta z_t=0$ recovers a Newton step for refining the prepared solution, whereas setting $r_t=0$ recovers the differential solution tracking rule in \lemref{lem:solution-sensitivity}. Thus, a single correction formula unifies preparation-time refinement and feedback-time solution tracking.
\end{remark}

\begin{algorithm}[t]
  \caption{$Delta$-Plan via Differential Solution Tracking at Time Step $t$}
  \label{alg:dst}
  \small
  \textbf{Given:} encoder $E_\phi$, world model $f_\theta$, objective $J$, refinement budget $m$, and step scales $\mathcal{S}$.
  \par\vspace{.1cm}\hrule\vspace{.1cm}
  \textbf{Preparation phase:} during $[t-1,t)$, before the next frame.
  \par\textbf{Input:} previous state $z_{t-1}$, action $a_{t-1}^{\mathrm{sol}}$ currently being executed, and previously selected sequence $A_{t-1}^{\mathrm{sol}}$.
  \begin{enumerate}[label=\arabic*.,leftmargin=*,itemsep=2pt,topsep=3pt,parsep=0pt,partopsep=0pt,series=dststeps]
    \item \textbf{Compute}\; $\begin{aligned}[t]
              \mathmakebox[2em][r]{\hat{z}_t} & \gets f_\theta(z_{t-1},a_{t-1}^{\mathrm{sol}}), \quad A_t^{(0)} \gets \operatorname{shift}(A_{t-1}^{\mathrm{sol}}).
            \end{aligned}$
    \item \textbf{for} $j=0,\ldots,m-1$\\
          $\begin{aligned}[t]
              \mathmakebox[6.6em][r]{r_t^{(j)}} & \gets \nabla_AJ(A_t^{(j)},\hat{z}_t),                                                                                            \\
              \widetilde{H}_t^{(j)}             & \overset{\text{FD}}{\gets} \nabla^2_{AA}J(A_t^{(j)},\hat{z}_t),\;\text{\footnotesize{(approx. via finite differences)}}          \\
              \tau_t^{(j)}                      & \gets \underset{\tau\in\mathcal{S}}{\operatorname{argmin}}\, J(A_t^{(j)}-\tau [\widetilde{H}_t^{(j)}]^{-1} r_t^{(j)},\hat{z}_t), \\
              A_t^{(j+1)}                       & \gets A_t^{(j)}-\tau_t^{(j)} [\widetilde{H}_t^{(j)}]^{-1} r_t^{(j)}.
            \end{aligned}$
    \item \textbf{Compute}\; $\begin{aligned}[t]
              \mathmakebox[2em][r]{r_t} & \gets \nabla_AJ(A_t^{(m)},\hat{z}_t),                                   \\
              \widetilde{H}_t           & \overset{\text{FD}}{\gets} \nabla^2_{AA}J(A_t^{(m)},\hat{z}_t),~
              \widetilde{M}_t \overset{\text{FD}}{\gets} \nabla^2_{Az}J(A_t^{(m)},\hat{z}_t),                     \\
              \widetilde{H}_t           & = L_tD_tL_t^\top. \;\; \text{\footnotesize{($LDL^\top$ factorization)}}
            \end{aligned}$
    \item \textbf{Cache} $\hat{z}_t,\;A_t^{(m)},\;r_t,\;\widetilde{M}_t,\;L_t,\;D_t$.
  \end{enumerate}
  \textbf{Return:} cached quantities.
  \par\vspace{.1cm}\hrule\vspace{.1cm}
  \textbf{Feedback phase:} upon receiving $o_t$ at time $t$.
  \par\textbf{Input:} new observation $o_t$ and the cached quantities.
  \begin{enumerate}[resume=dststeps,label=\arabic*.,leftmargin=*,itemsep=2pt,topsep=3pt,parsep=0pt,partopsep=0pt]
    \item \textbf{Compute}\; $\begin{aligned}[t]
              \mathmakebox[2em][r]{\delta z_t} & \gets E_\phi(o_t)-\hat{z}_{t|t-1} = z_t - \hat{z}_{t|t-1},                                       \\
              \delta A_t                       & \gets - L_t^{-\top}D_t^{-1}L_t^{-1} ( r_t + \widetilde{M}_t \delta z_t ),                        \\
              \alpha_t^\star                   & \gets \underset{\alpha\in\mathcal{S}}{\operatorname{argmin}}\,J(A_t^{(m)}+\alpha\delta A_t,z_t), \\
              A_t^{\mathrm{sol}}               & \gets A_t^{(m)}+\alpha_t^\star\delta A_t.
            \end{aligned}$
  \end{enumerate}
  \textbf{Return:} $A_t^{\mathrm{sol}}$ and its first action $a_t^{\mathrm{sol}}$ for execution.
\end{algorithm}

\section{Preparation--Feedback Separation}
\label{sec:preparation-feedback}
This section describes the DST realization of the refinement and correction rules developed in
\secref{sec:dst}. The key is to construct the required second-order information from batched first-order gradients and complete the matrix factorization before the next observation arrives.

\subsection{Preparation Phase}
\paragraph{\textbf{Batched finite-difference derivatives}} To avoid second-order automatic differentiation, we construct the action Hessian and mixed derivative using finite differences (FD) of exact first-order gradients. Given action sequence $A$, we evaluate $J$ and its first-order gradients at the nominal sequence and its coordinate perturbations in a single batch. Specifically, the action-gradient and initial-state-gradient differences yield
\[
  \begin{aligned}
    [\mathcal D_\epsilon^{AA}(A,z)]_{i,:} & \triangleq\frac{
      [\nabla_AJ(A+\epsilon e_i,z)
          -\nabla_AJ(A,z)]^\top
    }{\epsilon},                                             \\
    [\mathcal D_\epsilon^{Az}(A,z)]_{i,:}
                                          & \triangleq\frac{
      [\nabla_zJ(A+\epsilon e_i,z)
          -\nabla_zJ(A,z)]^\top
    }{\epsilon},
  \end{aligned}
\]
where $i=1,\ldots,Td_a$, $e_i\in\mathbb R^{Td_a}$ denote the $i$-th coordinate vector, and $\epsilon>0$ the perturbation step. The corresponding Hessian and mixed-derivative approximations are
\[
  \begin{aligned}
    \widetilde H_\epsilon(A,z) & \triangleq
    \frac{1}{2}
    \left[\mathcal D_\epsilon^{AA}(A,z)
      +\mathcal D_\epsilon^{AA}(A,z)^\top
    \right],                                                              \\
    \widetilde M_\epsilon(A,z) & \triangleq\mathcal D_\epsilon^{Az}(A,z).
  \end{aligned}
\]
Thus, both derivative matrices are obtained from $T d_a+1$ batched evaluations of first-order gradients, without explicitly differentiating the gradients again.

\paragraph{\textbf{Precomputation and factorization}}
At $A_t^{(m)}$, we construct the final residual and derivative approximations using the same batched FD procedure:
\[
  \begin{aligned}
     & r_t=\nabla_AJ(A_t^{(m)},\hat z_{t|t-1}), \\
     & \widetilde H_t=\widetilde H_\epsilon
    (A_t^{(m)},\hat z_{t|t-1}),~\widetilde M_t=\widetilde M_\epsilon
    (A_t^{(m)},\hat z_{t|t-1}).
  \end{aligned}
\]
Then, the symmetric Hessian approximation is then factorized as $\widetilde H_t=L_tD_tL_t^\top$. The quantities $(\hat z_{t|t-1},A_t^{(m)}, r_t,\widetilde M_t,L_t,D_t)$ are cached for the subsequent feedback phase. Consequently, all gradient-based derivative evaluations and matrix factorization are completed before the next observation arrives.
\subsection{Feedback Phase}
Upon receiving the next observation $o_t$, the controller obtains $z_t=E_\phi(o_t)$ and evaluates the prediction error $\delta z_t=z_t-\hat z_{t|t-1}.$
Using the cached quantities, the DST correction is obtained from  $\widetilde H_t\delta A_t=-r_t-\widetilde M_t\delta z_t.$ Substituting the prepared $LDL^\top$ factorization reduces this system to three triangular/diagonal solves:
\[
  L_ty_t=-r_t-\widetilde M_t\delta z_t,~\quad
  D_tw_t=y_t,~\quad
  L_t^\top\delta A_t=w_t.
\]
Before execution, the controller checks several step scales along the correction, using the same set $\mathcal{S}$ as in preparation. Each scale defines a candidate $A_{t,\alpha}=A_t^{(m)}+\alpha\delta A_t$: $\alpha=0$ retains $A_t^{(m)}$, $\alpha=1$ gives the full-step candidate, and other scales shorten or extend the correction. The controller uses one batch of nonlinear world-model rollouts from $z_t$ to select the lowest-cost sequence:
\[
  \alpha_t^\star=\underset{\alpha\in\mathcal{S}}{\operatorname{argmin}}\;J(A_t^{(m)}+\alpha\delta A_t,z_t), \quad A_t^{\mathrm{sol}}=A_t^{(m)}+\alpha_t^\star\delta A_t.
\]
Here $A_t^{\mathrm{sol}}$ denotes the action sequence selected at time step $t$. Its first action $a_t^{\mathrm{sol}}$ is applied, and the remaining sequence supplies the next initial guess $A_{t+1}^{\mathrm{shifted}}$. \algref{alg:dst} summarizes our proposed controller.

\section{Experiments}
\label{sec:experiments}

To evaluate our method, we study three research questions (RQs): \textbf{RQ1:} How does $\Delta$-Plan compare with planning baselines in task performance and feedback latency across tasks? \textbf{RQ2:} How do computation budgets affect the task performance and feedback latency across methods? \textbf{RQ3:} How do residual and observation corrections affect control performance?

\begin{figure*}[t]
  \centering
  \setlength{\abovecaptionskip}{-3pt}
  \includegraphics[width=\textwidth]{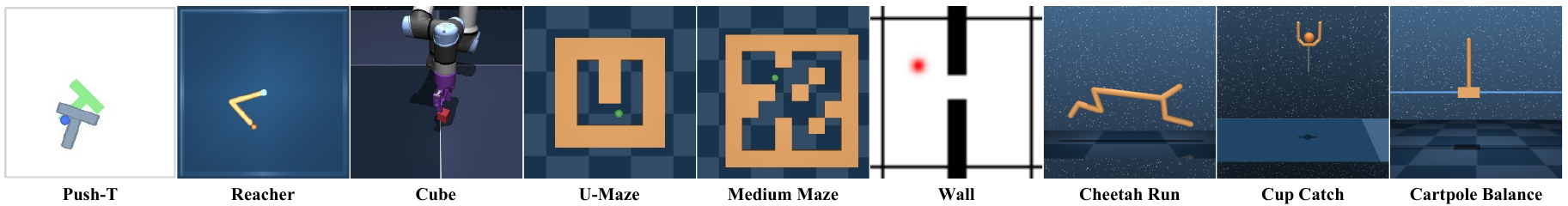}
  \caption{\textbf{Vision-based evaluation tasks.} The three groups use LeWM, Temporal Straightening, and RGB TD-MPC2 world models, respectively.}
  \label{fig:task-visualization}
  \vspace{-5pt}
\end{figure*}

\begin{table*}[t]
  \centering
  \caption{\textbf{Planning performance and time (ms) with visual world models and latent-distance costs.} SR denotes success rate over 50 paired episodes per task. Baselines report full planning time, while Ours reports feedback time followed by preparation time in parentheses, with $m$ refinement steps in preparation phase.}
  \label{tab:lewm-results}
  \setlength{\tabcolsep}{1.5pt}
  \begin{tabular*}{\textwidth}{@{\extracolsep{\fill}}l*{6}{cc}@{}}
    \toprule
    & \multicolumn{2}{c}{PushT} & \multicolumn{2}{c}{Reacher} & \multicolumn{2}{c}{Cube} & \multicolumn{2}{c}{U-Maze} & \multicolumn{2}{c}{Medium Maze} & \multicolumn{2}{c}{Wall} \\
    \cmidrule(lr){2-3}\cmidrule(lr){4-5}\cmidrule(lr){6-7}\cmidrule(lr){8-9}\cmidrule(lr){10-11}\cmidrule(l){12-13}
    Method & SR $\uparrow$ & Time $\downarrow$ & SR $\uparrow$ & Time $\downarrow$ & SR $\uparrow$ & Time $\downarrow$ & SR $\uparrow$ & Time $\downarrow$ & SR $\uparrow$ & Time $\downarrow$ & SR $\uparrow$ & Time $\downarrow$ \\
    \midrule
    CEM (30 iters) & 92\% & 361.19 & 58\% & 346.11 & 70\% & 351.14 & 94\% & 218.34 & \textbf{100\%} & 228.05 & \textbf{100\%} & 221.17 \\
    CEM (10 iters) & 86\% & 119.74 & 56\% & 125.55 & 78\% & 120.39 & 90\% & 84.50 & 98\% & 78.30 & \textbf{100\%} & 80.05 \\
    CEM (5 iters) & 70\% & 65.67 & \textbf{60\%} & 68.12 & 74\% & 66.73 & 90\% & 44.95 & 94\% & 50.16 & \textbf{100\%} & 43.24 \\
    CEM (1 iter) & 10\% & 20.11 & 36\% & 21.82 & 44\% & 20.90 & 88\% & 12.62 & 94\% & 12.94 & \textbf{100\%} & 12.04 \\
    \midrule
    GD (50 iters) & 46\% & 177.19 & 20\% & 186.37 & 66\% & 179.25 & 88\% & 157.88 & 96\% & 158.21 & 98\% & 161.22 \\
    GD (10 iters) & 44\% & 40.83 & 20\% & 41.43 & 72\% & 39.93 & 82\% & 35.03 & 96\% & 37.31 & \textbf{100\%} & 35.49 \\
    GD (5 iters) & 38\% & 26.58 & 20\% & 28.24 & 74\% & 25.65 & 82\% & 20.72 & 88\% & 20.10 & 98\% & 20.98 \\
    GD (1 iter) & 30\% & 14.20 & 18\% & 16.09 & 46\% & 15.76 & 86\% & 9.32 & 96\% & 8.75 & 78\% & 8.13 \\
    GRASP~\cite{psenka2026parallel} & 72\% & 2508.27 & 54\% & 2565.40 & 64\% & 2590.47 & 96\% & 2819.40 & 96\% & 2840.58 & 98\% & 2687.06 \\
    \midrule
    Ours ($m=0$) & 90\% & \textbf{2.68}~{\scriptsize (+7.67)} & \textbf{60\%} & \textbf{2.69}~{\scriptsize (+7.78)} & 80\% & 2.75~{\scriptsize (+12.61)} & \textbf{100\%} & \textbf{4.37}~{\scriptsize (+9.97)} & 98\% & 5.33~{\scriptsize (+10.76)} & \textbf{100\%} & 4.24~{\scriptsize (+10.16)} \\
    Ours ($m=1$) & 88\% & 2.70~{\scriptsize (+16.15)} & 58\% & \textbf{2.69}~{\scriptsize (+16.18)} & \textbf{82\%} & \textbf{2.73}~{\scriptsize (+25.87)} & \textbf{100\%} & 4.91~{\scriptsize (+19.14)} & \textbf{100\%} & 4.94~{\scriptsize (+18.75)} & \textbf{100\%} & \textbf{4.10}~{\scriptsize (+18.03)} \\
    Ours ($m=2$) & \textbf{94\%} & 2.70~{\scriptsize (+24.58)} & 56\% & 2.71~{\scriptsize (+24.63)} & \textbf{82\%} & 2.75~{\scriptsize (+39.06)} & \textbf{100\%} & 4.44~{\scriptsize (+26.22)} & 98\% & \textbf{4.32}~{\scriptsize (+26.54)} & 98\% & 4.18~{\scriptsize (+26.66)} \\
    \bottomrule
  \end{tabular*}
  \vspace{-10pt}
\end{table*}

\begin{table}[t]
  \centering
  \caption{\textbf{Planning performance and time (ms) with visual world models and learned reward/value networks.} Return is the mean over 10 paired episodes per task. Timing conventions and the definition of $m$ follow \tabref{tab:lewm-results}.}
  \label{tab:tdmpc2-rgb-results}
  \setlength{\tabcolsep}{0.4pt}
  \begin{tabular*}{\columnwidth}{@{\extracolsep{\fill}}l*{3}{cc}@{}}
    \toprule
    & \multicolumn{2}{c}{Cheetah Run} & \multicolumn{2}{c}{Cup Catch} & \multicolumn{2}{c}{Cartpole Balance} \\
    \cmidrule(lr){2-3}\cmidrule(lr){4-5}\cmidrule(l){6-7}
    Method & Return $\uparrow$ & Time $\downarrow$ & Return $\uparrow$ & Time $\downarrow$ & Return $\uparrow$ & Time $\downarrow$ \\
    \midrule
    MPPI (6 iters) & 519.6 & 10.28 & 789.8 & 10.23 & 996.5 & 10.09 \\
    GD (100 iters) & 441.7 & 44.97 & 838.5 & 46.17 & \textbf{997.6} & 45.72 \\
    \midrule
    Ours ($m=0$) & \textbf{520.0} & 1.06~{\scriptsize (+1.36)} & \textbf{850.0} & 1.05~{\scriptsize (+1.07)} & 995.1 & 1.06~{\scriptsize (+1.09)} \\
    Ours ($m=1$) & 487.3 & 1.09~{\scriptsize (+2.66)} & 805.0 & 1.02~{\scriptsize (+1.99)} & 994.4 & 1.09~{\scriptsize (+2.07)} \\
    Ours ($m=2$) & 507.7 & \textbf{1.05}~{\scriptsize (+3.90)} & 844.7 & \textbf{1.01}~{\scriptsize (+2.92)} & 995.1 & \textbf{1.03}~{\scriptsize (+2.88)} \\
    \bottomrule
  \end{tabular*}
\end{table}

\begin{table}[t]
  \centering
  \caption{\textbf{Feedback correction ablation on Cartpole Balance ($m=0$).}}
  \label{tab:cartpole-feedback-ablation}
  \setlength{\tabcolsep}{0.4pt}
  \begin{tabular*}{\columnwidth}{@{\extracolsep{\fill}}lcccc@{}}
    \toprule
    Metric & Joint & \shortstack{Observation only} & \shortstack{Residual only} & Neither \\
    \midrule
    Return $\uparrow$ & \textbf{995.06} & 957.89 & 989.27 & 741.72 \\
    Time $\downarrow$ & \shortstack{1.061~{\scriptsize (+1.087)}} & \shortstack{1.066~{\scriptsize (+1.038)}} & \shortstack{1.097~{\scriptsize (+1.083)}} & \shortstack{\textbf{1.043}~{\scriptsize (+1.036)}} \\
    \bottomrule
  \end{tabular*}
\end{table}

\subsection{Experimental Setup}
We evaluate $\Delta$-Plan on 9 vision-based tasks spanning manipulation, navigation, and locomotion, illustrated in \figref{fig:task-visualization}. We use publicly released pretrained world models for PushT, Cube, and Reacher from \cite{maes2026leworldmodel}, and for U-Maze, Medium Maze, and Wall from \cite{wang2026temporal}. For the remaining three tasks, we reproduce \cite{hansen2024td} locally using its official open-source code to train the world models and reward networks. For a fair comparison, no method uses the TD-MPC2 policy network as a prior. See the \hyperref[app:control-time-scales]{Appendix} for task configurations. The simulator pauses during planning. For $m=0$, $\Delta$-Plan's computation time including preparation remains within the replanning time budget.

For tasks without learned reward networks, we use goal-reaching costs based on latent-space distances and compare $\Delta$-Plan against (1) \textbf{CEM}; (2) gradient-descent (\textbf{GD}) Planner, which optimizes action sequences with Adam; and (3) \textbf{GRASP}~\cite{psenka2026parallel}, which uses gradient-based collocation. For tasks with learned reward and value networks, we compare against (1) \textbf{MPPI}, adapted from TD-MPC2 by removing policy-generated candidates and optimizing the terminal action directly; (2) \textbf{GD}. $\Delta$-Plan uses FD step $\epsilon = 0.01$ and step scale set $\mathcal{S}=\{0,\frac{1}{8},\frac{1}{4},\frac{1}{2},1,\frac{3}{2},2\}$. All experiments run on a single NVIDIA RTX~4090 GPU. We apply CUDA Graph acceleration wherever supported across the evaluated planners to minimize runtime overhead.

\subsection{Task Performance and Feedback Latency}

\tabref{tab:lewm-results} shows that $\Delta$-Plan achieves competitive success rates with lower feedback latency than the baselines. \tabref{tab:tdmpc2-rgb-results} extends this finding to learned reward/value objectives. Preparing derivatives of both dynamics and learned costs keeps their differentiation off the feedback path, supporting fast responses across planning objectives.

\subsection{Performance under Different Computation Budgets}

Reducing CEM and GD iterations in \tabref{tab:lewm-results} shortens planning time but may reduce performance. Even their one-iteration variants have higher feedback latency than $\Delta$-Plan ($m=0$). Increasing $m$ allocates more computation to preparation while feedback time remains nearly unchanged, separating refinement from response. These results demonstrate the efficiency and effectiveness of $\Delta$-Plan.

\subsection{Ablation of Feedback Corrections}

Residual correction in \tabref{tab:cartpole-feedback-ablation} recovers most of the return lost without correction. Adding observation correction yields the highest mean return at similar latency, supporting complementary roles in reducing optimization error and compensating for prediction error.

\section{Conclusion and Discussion}

We presented $\Delta$-Plan, which uses local derivatives of a world-model planning objective to prepare action corrections before the next observation. Batched derivative estimation and cached factorization leave only a linear solve and the evaluation of a few candidates on the feedback path. Experiments with latent-distance costs and learned reward objectives demonstrate millisecond feedback with competitive performance in the evaluated tasks. These results support using frozen visual world models for low-latency online control without additional policy training.

Future work will investigate whether and when shorter planning latency translates into higher task success or return. We also plan real-robot experiments to measure end-to-end camera-to-command latency and evaluate robustness to sensing noise, actuator delays, and model mismatch. These experiments will test whether preparation finishes between observations and whether faster corrections improve physical task performance.

\appendix[Task Configurations]
\label{app:control-time-scales}

\begin{table}[h]
  \centering
  \caption{\small \textbf{Configurations of the nine tasks.}}
  \label{tab:control-time-scales}
  \fontsize{6}{7}\selectfont
  \setlength{\tabcolsep}{1.3pt}
  \renewcommand{\arraystretch}{0.95}
  \begin{tabular*}{\columnwidth}{lccccccccc}
    \toprule
    Configuration & PushT & Reacher & Cube & U-Maze & \shortstack{Medium\\Maze} & Wall & \shortstack{Cheetah\\Run} & \shortstack{Cup\\Catch} & \shortstack{Cartpole\\Balance} \\
    \midrule
    Latent Dimension & 192 & 192 & 192 & 394 & 394 & 394 & 512 & 512 & 512 \\
    Action Dimension & 10 & 10 & 25 & 10 & 10 & 10 & 6 & 2 & 1 \\
    World Model $dt$ (ms) & 500 & 200 & 250 & 250 & 250 & -- & 20 & 40 & 20 \\
    Prediction Horizons & 5 & 5 & 5 & 5 & 5 & 5 & 3 & 3 & 3 \\
    Execution Horizons & 1 & 1 & 1 & 1 & 1 & 1 & 1 & 1 & 1 \\
    Replanning Frequency (Hz) & 2 & 5 & 4 & 4 & 4 & -- & 50 & 25 & 50 \\
    Replanning Time Budget (ms) & 500 & 200 & 250 & 250 & 250 & -- & 20 & 40 & 20 \\
    \bottomrule
  \end{tabular*}
  \par\vspace{2pt}
  \parbox{\columnwidth}{\raggedright\scriptsize
    \textit{Note:} Wall has no specified physical timestep.}
\end{table}

\clearpage
\bibliographystyle{IEEEtran}
\bibliography{paper_refs}

\end{document}